\ifdefined\pdfoutput
\pdfoutput=1
\fi
\documentclass{article}

\PassOptionsToPackage{numbers,sort&compress}{natbib}
\usepackage[preprint]{neurips_2026}

\usepackage[utf8]{inputenc}
\usepackage[T1]{fontenc}
\usepackage{amsmath,amssymb,amsfonts}
\usepackage{graphicx}
\usepackage{booktabs}
\usepackage{microtype}
\usepackage{xcolor}
\usepackage{enumitem}
\usepackage{algorithm}
\usepackage{algorithmic}

\definecolor{execgreen}{HTML}{0F7350}
\definecolor{verblue}{HTML}{16529A}
\definecolor{monpurple}{HTML}{5E2CA5}
\newcommand{\roleexec}{\textcolor{execgreen}{\textbf{Executor}}}
\newcommand{\rolever}{\textcolor{verblue}{\textbf{Verifier}}}
\newcommand{\rolemon}{\textcolor{monpurple}{\textbf{Monitor}}}

\definecolor{linkblue}{HTML}{1B4F72}
\usepackage[colorlinks=true, linkcolor=linkblue, citecolor=linkblue, urlcolor=linkblue]{hyperref}
\hypersetup{pdftitle={Cell-RSI: Recursive Self-Improvement Agents for Cell State Evolution in Embryo Development}, pdfauthor={Yang Liu, He Wang, Qianqian Xu, Peisong Wen, Siran Dai, Qingming Huang}}

\renewcommand{\acksection}{\section*{Acknowledgments}}

\makeatletter
\renewcommand{\@notice}{\enlargethispage{2\baselineskip}}
\makeatother

\title{Cell-RSI: Recursive Self-Improvement Agents for\\ Cell State Evolution in Embryo Development}

\author{%
  {\small\textbf{Yang Liu}$^{1}$,\, \textbf{He Wang}$^{2}$,\, \textbf{Qianqian Xu}$^{3,4,*}$,\, \textbf{Peisong Wen}$^{1}$,\, \textbf{Siran Dai}$^{5,6}$,\, \textbf{and Qingming Huang}$^{1,3,*}$}\\[2pt]
  {\small $^{1}$School of Computer Science and Technology, University of Chinese Academy of Sciences}\\[-0.5pt]
  {\small $^{2}$Department of Laboratory Medicine, Peking University Third Hospital}\\[-0.5pt]
  {\small $^{3}$State Key Laboratory of AI Safety, Institute of Computing Technology, CAS}\\[-0.5pt]
  {\small $^{4}$Beijing Academy of Artificial Intelligence}\\[-0.5pt]
  {\small $^{5}$Institute of Information Engineering, Chinese Academy of Sciences}\\[-0.5pt]
  {\small $^{6}$School of Cyber Security, University of Chinese Academy of Sciences}
}

\begin{document}

\maketitle
\vspace{-8pt}
\begingroup
\renewcommand\thefootnote{\fnsymbol{footnote}}
\footnotetext[1]{Corresponding authors.}
\endgroup

\begin{abstract}
Virtual embryo modeling aims to predict how embryonic cells modulate gene expression, organize into 3D tissues, and respond to genetic perturbations. Because single-cell and spatial transcriptomic profiles capture only static snapshots of embryos, uncovering the biological principles that govern cellular evolution across unobserved stages and knockouts remains difficult. Recent autonomous agents can iteratively discover and test such developmental rules from data, yet optimizing a scalar validation score alone can erode cellular heterogeneity or deplete major lineages. To this end, we present \mbox{\textbf{Cell-RSI}}, a recursive self-improvement framework that models each developmental task as constrained cell-state evolution with explicit verification and decision control. Under a fixed policy, toolset, and evaluator, one agent alternates among three roles. The \roleexec{} proposes model edits, the \rolever{} runs matched-seed validation and post-refit biological checks, and the \rolemon{} accepts or rejects updates and logs failures for the next round. Across T1, T2 Embryo, T2 Heart, and T3, Cell-RSI improved local accuracy over baselines while rejecting biologically invalid updates and recovering developmental patterns. On the Phase~3 Agent Track test-set leaderboard of the NeurIPS 2026 Virtual Embryo Challenge, our team, \mbox{MR-CAS}, ranked first with a weighted composite score of \textbf{238.34}.
\end{abstract}

\section{Introduction}

A central goal of developmental biology is to predict how changes in gene expression shape the cells and tissues of an embryo. Single-cell transcriptomic atlases chart cell lineages throughout mouse development \cite{pijuan2019single,cao2019single,qiu2024timelapse}. Complementary studies trace cell fates and use spatial transcriptomics to map cells within tissues \cite{chen2015spatially,farrell2018single,wagner2018single,lohoff2022integration,chen2022spatiotemporal,qiu2024spateo}. These atlases describe development in detail, yet each experiment captures only a few moments in the life of an embryo. Predicting how a tissue develops between observations, or how it responds when a gene is disrupted, remains difficult. A model must account for changes within individual cell types as well as shifts in their abundance and spatial organization.

Building predictive models across unobserved transitions still depends on manual rounds of hypothesis design and error analysis. To accelerate this iteration, recent autonomous coding agents write, test, and refine algorithms directly against automated evaluators \cite{romera2024mathematical,novikov2025alphaevolve,lu2024ai,jiang2025aide}. Developmental biology presents a deeper scientific challenge than routine code optimization. Because single-cell and spatial transcriptomic assays sample unpaired snapshots across stages and genotypes, distinct cellular dynamics can agree on coarse expression averages yet diverge in lineage structure, spatial organization, and perturbation responses \cite{schiebinger2019optimal,tong2020trajectorynet,qiu2024spateo,klein2025mapping,bunne2023learning,roohani2024predicting}. Discovering valid rules of cellular state evolution requires pairing quantitative accuracy with biological verification of cellular heterogeneity and lineage fidelity across unobserved stages and perturbations.

We investigate this problem in the Virtual Embryo Challenge \cite{cao2026towards,ve2026challenge,zhang2026heart}, covering cardiac transcriptome extrapolation, 3D tissue morphogenesis, and mesodermal knockout prediction. Every task requires generalizing beyond the stages or genotypes available during local selection. In cardiac extrapolation, for instance, favoring late-maturation expression can boost accuracy at an earlier validation stage yet skew lineages and underrepresent cardiomyocytes at a later target stage. Preventing such failures requires an autonomous workflow that tests model hypotheses against developmental constraints and uses failure diagnostics to guide the next iteration.

\begin{figure}[t]
  \centering
  \includegraphics[width=0.98\textwidth]{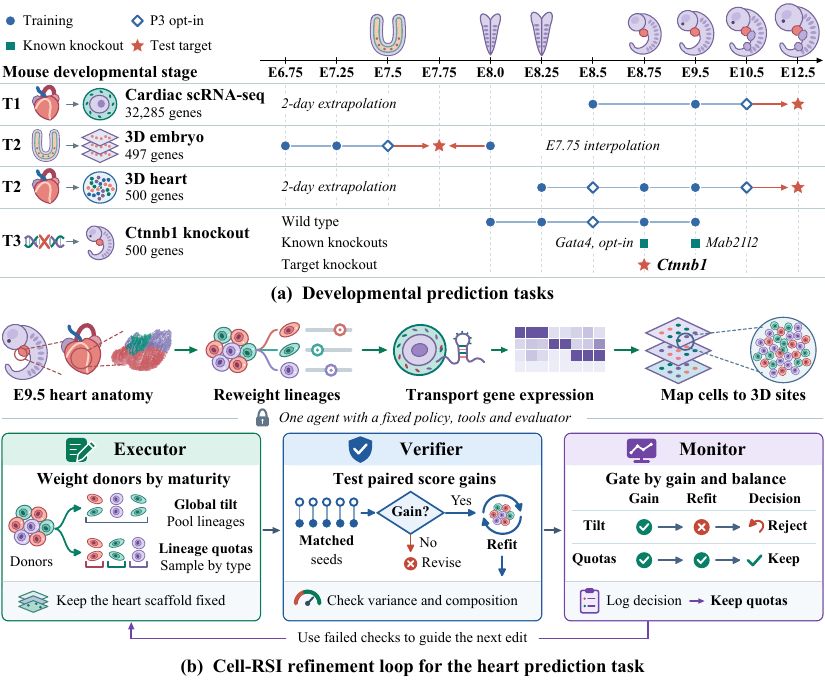}
  \caption{\textbf{Overview of the developmental prediction tasks and Cell-RSI.} \textbf{(a)}~Using observed single-cell RNA-seq, spatial, and knockout profiles (diamonds mark optional Phase~3 stages), the four tasks infer and predict embryonic gene expression, 3D tissue organization, or perturbation states at target stages. \textbf{(b)}~The Cell-RSI recursive refinement loop, where one agent alternates as \roleexec{} to propose model edits, \rolever{} to test matched-seed gains and post-refit biological checks, and \rolemon{} to gate updates and feed failures into the next round (schematic adapted from Spateo \cite{qiu2024spateo}).}
  \label{fig:framework}
\end{figure}

To address this challenge, we introduce \textbf{Cell-RSI}, a recursive self-improvement framework for modeling cellular state evolution in embryonic development. Cell-RSI combines paired local validation with post-refit biological checks on predicted cells. As shown in Figure~\ref{fig:framework}, one agent alternates among three roles under a fixed policy. The \roleexec{} proposes targeted model changes, the \rolever{} evaluates matched-seed accuracy and refitted predictions, and the \rolemon{} accepts or rejects updates and logs failures for subsequent rounds.

This loop applies across tasks because each model transforms source embryonic cells into a target state via donor reweighting, expression updates, and, in spatial tasks, 3D assignments. Across T1, T2 Embryo, T2 Heart, and T3, Cell-RSI outperformed starting baselines and recovered specific developmental patterns. It sharpened lineage-specific \textit{Postn} boundaries on T1, recovered germ-layer polarity on T2 Embryo, switched from maturity tilting to lineage quotas after catching cardiomyocyte loss on T2 Heart, and separated \textit{Tbx5}--\textit{Wnt2} and \textit{Tbx1}--\textit{Fgf8} programs under \textit{Ctnnb1} deletion on T3. On the Phase~3 Agent Track test-set leaderboard, our team, \mbox{MR-CAS}, ranked first with a weighted composite score of 238.34.

\section{Related Work}

\subsection{Computational Developmental Biology}

Single-cell transcriptomic methods infer developmental trajectories and learn shared representations through graph embedding, variational inference and data integration \cite{qiu2017reversed,lopez2018deep,stuart2019comprehensive}. Other studies explored lineage relationships \cite{farrell2018single,wagner2018single}, RNA velocity and time-resolved RNA kinetics \cite{lamanno2018rna,bergen2020generalizing,qiu2020massively,ren2023spatiotemporally}, causal regulatory networks and vector fields \cite{qiu2020inferring,qiu2022mapping,zeng2026predictive}, and fate mapping \cite{lange2022cellrank,weiler2024cellrank}. Single-cell and spatial transcriptomic atlases of mouse embryogenesis provide a reference for these analyses \cite{pijuan2019single,cao2019single,lohoff2022integration,chen2022spatiotemporal,qiu2024timelapse}.

Optimal transport provides a principled way to align cellular states across developmental stages, relying on entropic regularization \cite{cuturi2013sinkhorn,peyre2019computational} and unbalanced scaling \cite{chizat2018scaling} to account for uneven proliferation and death in developmental trajectories \cite{schiebinger2019optimal,klein2025mapping}. Flow matching, rectified flows, and stochastic interpolants \cite{albergo2023building,liu2023flow,lipman2023flow}, together with continuous neural dynamics for cellular trajectories \cite{tong2020trajectorynet,yeo2021generative,huguet2022manifold,tong2024improving}, extend discrete couplings into continuous trajectories in gene space. Parallel efforts map gene expression onto 3D tissue scaffolds \cite{nitzan2019gene,biancalani2021deep,zeira2022alignment,qiu2024spateo} or predict perturbation outcomes and learn transferable cell representations \cite{dixit2016perturb,norman2019exploring,lotfollahi2019scgen,lotfollahi2023predicting,bunne2023learning,kamimoto2023dissecting,roohani2024predicting,theodoris2023transfer,cui2024scgpt,hao2024large,bunne2024how,tejada2025nicheformer}. Selecting models that generalize reliably across developmental stages and unseen perturbations remains a core open challenge \cite{cao2026towards}.

\subsection{Autonomous Scientific Agents}

Machine learning models have accelerated protein structure prediction and materials discovery \cite{jumper2021highly,wang2023scientific,merchant2023scaling}, while autonomous laboratories and language-model agents increasingly support chemical synthesis, tool use, and biological design \cite{szymanski2023autonomous,boiko2023autonomous,bran2024augmenting,swanson2025virtual}. In automated algorithm design, evolutionary frameworks such as FunSearch and AlphaEvolve pair language models with programmatic verifiers \cite{romera2024mathematical,novikov2025alphaevolve}. Related lines of work span formal self-modification \cite{schmidhuber2007godel}, interleaved reasoning and tool use \cite{yao2023react}, and feedback-driven refinement of responses, code, or agent architectures \cite{shinn2023reflexion,madaan2023self,zelikman2024self,yuksekgonul2025optimizing,hu2025automated,yin2025godel,zhang2026darwin,srikanth2026recursive}. Evaluation suites and coding agents such as MLAgentBench, SWE-agent, AI Scientist, and AIDE further evaluate or automate experimental iteration \cite{huang2024mlagentbench,yang2024swe,lu2024ai,yamada2025ai,jiang2025aide}. Because repeated selection on fixed biological validation splits risks adaptive overfitting \cite{dwork2015reusable}, Cell-RSI pairs validation scoring with post-refit biological constraints.

\subsection{Spatiotemporal Representation Learning}

Modeling embryonic morphogenesis and cellular state transitions requires representations that capture both spatial structure and temporal continuity across stages. Recent work on structured generative dynamics and spatiotemporal representation learning \cite{liu2026perception,liu2025bootstrapping}, with point tracking, hierarchical matching, and temporal correspondence \cite{karaev2024cotracker,bardes2024vjepa,liu2024not,liu2025when,liu2026variation}, examines how evolving systems maintain structural consistency over time. Image-based cellular profiling and self-supervised visual learning \cite{bray2016cell,caicedo2017data,chandrasekaran2024three,oquab2024dinov2,dai2025exploring} also preserve fine-grained spatial and phenotypic variation across single cells.

\section{Method}

\subsection{Problem Formulation}

The Virtual Embryo Challenge \cite{ve2026challenge,zhang2026heart} comprises four developmental prediction tasks. Let $\mathcal{P}_{t,g}$ denote the observed embryonic cells on embryonic day $t$ with genotype $g$, either wild type or knockout. For each cell $i$, counts are normalized to $10^4$ transcripts per cell, denoted by $\tilde{c}_i$, giving log-normalized expression $x_i=\log(1+\tilde{c}_i)\in\mathbb{R}_{\geq 0}^{G}$. Spatial assays also provide unregistered 3D positions $r_i\in\mathbb{R}^3$ in arbitrary per-embryo coordinate units. For each task, Cell-RSI evaluates candidate edits on an observed local validation split and then refits the promoted model on all permitted stages to predict the held-out Phase~3 test target.
\begin{itemize}[nosep,leftmargin=1.4em]
  \item \textbf{T1 Cardiac Temporal} predicts E12.5 cardiac scRNA-seq from official E8.5--E9.5 training and Phase~3 opt-in E10.5 data. Local validation predicts E10.5 from E8.5 and E9.5.
  \item \textbf{T2 Embryo Interpolation} predicts E7.75 3D profiles from official E6.75, E7.25, and E8.0 training and Phase~3 opt-in E7.5 data. Local validation interpolates E7.5 from E7.25 and E8.0.
  \item \textbf{T2 Heart Extrapolation} predicts the E12.5 3D heart from official E8.25, E8.75, and E9.5 training and Phase~3 opt-in E8.5 and E10.5 data. Local validation extrapolates E9.5 to E10.5 on depth-matched regions and whole hearts.
  \item \textbf{T3 Genetic Perturbation} predicts the E8.75 mesodermal \textit{Ctnnb1} knockout from official wild-type embryos (E8.0--E9.5), an E9.5 \textit{Mab21l2} knockout, and two Phase~3 opt-in E8.75 \textit{Gata4} knockout replicates.
\end{itemize}
The overall competition score averages the two spatial tasks and sums them with T1 and T3 \cite{ve2026challenge} as
\begin{equation}
  S_{\mathrm{total}}(\mathcal{M}) = S_{\mathrm{T1}}(f_{\mathrm{T1}}) + \frac{1}{2} S_{\mathrm{T2e}}(f_{\mathrm{T2e}}) + \frac{1}{2} S_{\mathrm{T2h}}(f_{\mathrm{T2h}}) + S_{\mathrm{T3}}(f_{\mathrm{T3}}).
  \label{eq:composite}
\end{equation}
Each task is scored using complementary metrics of expression, cellular state, spatial architecture, and perturbation response. DES and DCS measure differential expression similarity and directional concordance, MMD compares single-cell expression distributions via maximum mean discrepancy, and CSS measures gene co-expression. For spatial tasks, SDD, ODS, TSR, and NFS assess spatial distance distribution, occupancy distribution, tissue scale ratio, and neighborhood fidelity. For T3, PSS measures perturbation severity.

\subsection{Recursive Self-Improvement Framework}

\begin{algorithm}[t]
\caption{Recursive Self-Improvement Loop in Cell-RSI}
\label{alg:cellrsi}
\small
\begin{algorithmic}[1]
\REQUIRE Starter model $M_0$, deterministic verifier $\mathcal{V}$, constraint suite $\mathcal{C}$, round budget $R$
\ENSURE Promoted predictor $M^*$ and decision memory $\mathcal{H}_{R+1}$
\STATE Set $M_1 \leftarrow M_0$ and initialize $\mathcal{H}_1$ with the starter scores and biological checks
\FOR{$r = 1$ \textbf{to} $R$}
  \STATE [\roleexec{}] Propose $K$ focused edits $\{M'_{r,j}\}_{j=1}^{K} \leftarrow \mathcal{E}(M_r, \mathcal{H}_r)$
  \FOR{$j = 1$ \textbf{to} $K$ \textbf{in parallel}}
    \STATE [\rolever{}] Run five-seed paired validation $(\Delta v_{r,j}, \sigma_{r,j}, \{\Delta v_{r,j,k}\}) \leftarrow \mathcal{V}(M'_{r,j}, M_r)$
    \STATE [\rolever{}] Set $c_{r,j}\gets\mathrm{FAIL}$. If score criteria hold, refit and set $c_{r,j}\gets\mathcal C(M'_{r,j})$
  \ENDFOR
  \STATE [\rolemon{}] Collect $A_r = \{j \mid \Delta v_{r,j} > \tau_v\sigma_{r,j} \land (\forall k,\,\Delta v_{r,j,k} \ge -\delta_k) \land c_{r,j}=\mathrm{PASS}\}$
  \STATE [\rolemon{}] If $A_r\ne\emptyset$, combine compatible edits from $A_r$ and re-verify both criteria
  \STATE Set $M_{r+1}$ to the verified update or keep $M_r$. Log the decision and failed checks in $\mathcal{H}_{r+1}$
\ENDFOR
\RETURN $M^* \leftarrow M_{R+1}$
\end{algorithmic}
\end{algorithm}

Figure~\ref{fig:framework} and Algorithm~\ref{alg:cellrsi} summarize the Cell-RSI recursive self-improvement loop. Under a locked Agent Track setup \cite{ve2026challenge}, the starter model $M_0$, deterministic evaluator $\mathcal{V}$, biological constraint suite $\mathcal{C}$, agent policy, and toolset are fixed before launch, and only the cell-state models evolve across rounds $r=1,\dots,R$ with recorded outcome history $\mathcal{H}_r$.
\begin{enumerate}[nosep,leftmargin=1.4em]
  \item The \roleexec{} inspects $M_r$ and failure history $\mathcal{H}_r$ to propose $K$ targeted model modifications $\{M'_{r,j}\}_{j=1}^K$, each addressing one modeling mechanism such as flow integration, covariance masking, spatial assignment, or regulatory priors.
  \item The \rolever{} evaluates each candidate against two coupled verification criteria within the same round, both of which must be satisfied for promotion. First, paired local validation compares the candidate with its parent across five matched seeds controlling subsampling and calibration (depth-matched when needed), yielding mean gain $\Delta v_{r,j}$, paired standard deviation $\sigma_{r,j}$, and per-metric shifts $\{\Delta v_{r,j,k}\}$. Candidates meeting these score thresholds are then refitted for the target stage and checked against structural and biological constraints $\mathcal{C}(\cdot)$.
  \item The \rolemon{} accepts a candidate or combined update $M'$ under the empirical signal-to-noise criterion
  \begin{equation}
    \mathrm{Accept}(M', M_r) \iff \Delta v > \tau_v \sigma \;\land\; \big(\forall k,\; \Delta v_k \ge -\delta_k\big) \;\land\; \mathcal{C}(M') = \mathrm{PASS},
    \label{eq:monitor_gate}
  \end{equation}
  with $\tau_v = 0.50$ and $\delta_k = 1.50$. To limit adaptive overfitting on a fixed validation split \cite{dwork2015reusable}, combined updates are re-tested across whole-heart and leave-one-knockout checks before promoting $M_{r+1}$, and all outcomes are recorded in $\mathcal{H}_{r+1}$.
\end{enumerate}
Closing the loop, each promoted model $M_{r+1}$ becomes the next parent while $\mathcal{H}_{r+1}$ feeds verified gains and failure diagnostics back to the \roleexec{}, enabling recursive self-improvement.

\subsection{Unified Constrained Cell-State Model}

To unify the search space across all four tasks, Cell-RSI casts each predictor as a constrained transformation of source cells $\mathcal{P}_{\mathrm{src}}$ into a target distribution $\widehat{\mathcal{P}}$ via donor weights $w$, an expression map $T_\theta$, and a spatial assignment $\pi_R$, subject to biological constraints $\mathcal{C}_{\mathrm{bio}}$, as
\begin{equation}
  \widehat{\mathcal{P}} = \mathcal{F}_{w,\theta,R}(\mathcal{P}_{\mathrm{src}})
  \triangleq (\pi_R \circ T_\theta)_{*}\,\mathcal{P}_{\mathrm{src}}^{w},
  \qquad \text{s.t.}\quad \widehat{\mathcal{P}} \in \mathcal{C}_{\mathrm{bio}},
  \label{eq:unified}
\end{equation}
where $(\cdot)_{*}$ denotes the pushforward of the $w$-reweighted source distribution $\mathcal{P}_{\mathrm{src}}^{w}$. The feasible set $\mathcal{C}_{\mathrm{bio}}$ enforces task-specific bounds on mean expression shift $\|\mu(\widehat{\mathcal{P}})-\mu_{\mathrm{ref}}\|_2$, total transcriptomic variance $\operatorname{tr}\Sigma(\widehat{\mathcal{P}})$, mean detected genes per cell $\bar{d}(\widehat{\mathcal{P}})$, and lineage composition $\rho(\widehat{\mathcal{P}})$. Below are the final task-specific operators evolved by the agent.

\paragraph{T1. Cardiac Temporal Extrapolation.}
For transcriptomes, $\pi_R$ is the identity, and E10.5 anchor cells are mixed with transported cells within each lineage. The evolved T1 predictor estimates entropic unbalanced optimal transport couplings $\Pi$ \cite{cuturi2013sinkhorn,chizat2018scaling} in a standardized SVD space and draws cell pairs with probabilities proportional to $\Pi_{ij}$ to train an ensemble of velocity fields \cite{lipman2023flow,tong2024improving}. Fourth-order Runge--Kutta integration yields latent shifts $\Delta z_i\in\mathbb{R}^{1\times d}$. It tapers component $k$ by $1/[1+(k/k_0)^2]$ to form $\Delta z_i^{\mathrm{tap}}$ and projects back through the basis matrix $V_d\in\mathbb{R}^{d\times G}$. For expression vector $x_i\in\mathbb{R}^{1\times G}$, scaling the shift by $\lambda_{\mathrm{cov}}$ and clipping at magnitude $c$ gives
\begin{equation}
  \delta_i=\operatorname{clip}_{[-c,c]}\!\left(\lambda_{\mathrm{cov}}\Delta z_i^{\mathrm{tap}}V_d\right),\qquad
  y_i=\operatorname{clip}_{[0,x_{\max}]}\!\left(x_i+\mathbf{1}_{\{x_i>0\}}\odot(\delta_i-\bar{\delta}_{\mathrm{nz}})\right),
  \label{eq:t1_operator}
\end{equation}
where $x_{\max}=\log(1+10^4)$ denotes the log-CP10K ceiling and $\bar{\delta}_{\mathrm{nz}}$ averages the update for each gene over cells expressing it in that lineage. After clipping, genes are rescaled toward their target means and renormalized to log-CP10K. Two transport branches apply the atlas-guided maturation shift either before or after this covariance update.

\paragraph{T2. Spatial Morphogenesis.}
For each spatial task, a 3D coordinate scaffold $R_{\mathrm{tgt}}$ is constructed from official stages and held fixed during refinement of $T_\theta$ and $\pi_R$. On T2 Embryo, $T_\theta$ partitions donors via joint SVD into four expression groups, adjusts counts within each group, and synchronizes global gene means. On T2 Heart, $w$ up-weights mature donors under per-lineage retention quotas, and $T_\theta$ advances linear CP10K counts with a two-stage maturation rate. Both tasks optimize $\pi_R$ by one-to-one linear assignment, where $B$ spans all sites in each of ten embryo sweeps and one local spatial block per sweep across twenty heart sweeps, solving
\begin{equation}
  \pi^* \in \operatorname*{arg\,min}_{\pi \in \mathcal{S}_B} \sum_{i\in B} \Big( \|\tilde{e}_{\pi(i)} - \hat{e}_i\|_2^2 + \gamma_{\mathrm{sp}}\,\|\tilde{r}_{\pi(i)} - r_i\|_2^2 \Big),
  \label{eq:t2_bijection}
\end{equation}
where $\mathcal S_B$ is the set of permutations of $B$, matching donor embeddings $\tilde e$ to site targets $\hat e$ while $\gamma_{\mathrm{sp}}$ penalizes displacement from current positions $\tilde r$ to target coordinates $r$.

\paragraph{T3. Genetic Perturbation Response.}
Deleting \textit{Ctnnb1} in mesodermal progenitors disrupts canonical Wnt signaling in the second heart field, impairing progenitor expansion and cardiac looping \cite{klaus2007distinct,lin2007beta,kwon2007canonical,klaus2012wnt}. On T3, we use only official competition datasets together with published Wnt and cardiogenesis gene sets. First, $w$ harmonizes cell-type labels across stages, filters technical artifacts, mixes stages and known knockouts to represent developmental arrest, and imputes sparse MERFISH counts from nearby cells of the same lineage where available. Next, $T_\theta$ scales linear counts before log-CP10K normalization in targeted lineages as
\begin{equation}
  \hat{x}_i^{\mathrm{KO}}=\log\!\Big(1+\mathrm{CP10K}\big(c_i^{\mathrm{arrest}}\odot f^{\omega_{\mathrm{comp}}(i)}\big)\Big),\qquad
  \mu_{\mathrm{target}}=[\mu_{\mathrm{arrest}}+\eta\,d_{\mathrm{bio}}]_+.
  \label{eq:t3_operator}
\end{equation}
Here $\omega_{\mathrm{comp}}(i)$ marks putative \textit{Mesp1}-lineage cells, and $f\in[0.35,3.00]^G$ is fitted so that mean log expression in that compartment moves toward $\mu_{\mathrm{target}}$. The direction $d_{\mathrm{bio}}$ combines cross-knockout effects, wild-type MERFISH and scRNA-seq gene associations, and Wnt/maturation priors. Predicted cells are drawn from a mixture of three models spanning distinct prior strengths $\eta$, including $\eta=0$, with coordinates sampled without replacement from the E8.75 wild-type embryo.

\section{Experiments}

\subsection{Experimental Setup}

\paragraph{Autonomous Execution Protocol.}
We track a single locked recursive self-improvement run from Starter through two checkpoints to Final using the Antigravity Autonomous Coding Agent with Gemini~4 Neon (\texttt{gemini-4-neon-xhigh}). Before launch, the policy, toolset, and evaluator were fixed, and all candidate generation, verification, and promotion ran autonomously without human intervention. Trajectories, prompts, and code histories are archived locally and available upon request. Under identical five-seed draws and splits, the \rolever{} compares each candidate against its parent and Starter, depth-matching T2 Heart and T3. On T3, leave-one-knockout validation averages the two \textit{Gata4} replicates before equal weighting with \textit{Mab21l2}. Submitted cell counts follow challenge specifications and are unscored.

\paragraph{Data Sources and Preprocessing.}
Every predicted cell comes strictly from official training and Phase~3 opt-in validation datasets \cite{ve2026challenge,zhang2026heart}, with no external cells injected. Under competition rules, three public mouse cardiac scRNA-seq datasets, \texttt{GSE193346} \cite{feng2022single}, \texttt{GSE230531} \cite{ren2023single}, and \texttt{GSE109247} \cite{wunnemann2020loss} compiled in \texttt{GSE150817} \cite{feulner2026transcriptional}, were filtered before analysis to remove every held-out stage and exclusion window and were used only to calibrate gene-level cardiac maturation trends. External reference cells for T1 were annotated by a classifier trained solely on official E9.5 training and Phase~3 opt-in E10.5 data. T2 Embryo and T3 relied exclusively on official datasets, with published cardiac Wnt literature guiding the T3 prior \cite{klaus2007distinct,lin2007beta,kwon2007canonical,klaus2012wnt}.

\subsection{Iterative Refinement Dynamics and Decision Analysis}

\begin{figure}[t]
  \centering
  \includegraphics[width=0.92\textwidth]{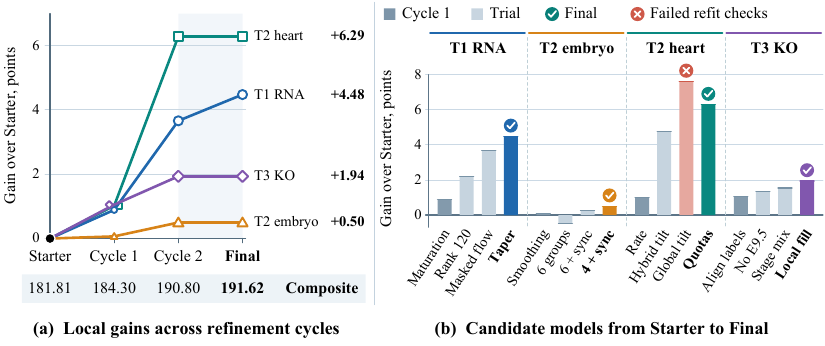}
  \caption{Local five-seed validation gains over Starter across T1, T2 Embryo, T2 Heart, and T3 ($n=5$). \textbf{(a)}~Mean trajectories with heart-crop composite below each checkpoint, where shading marks the final T1 update. \textbf{(b)}~Representative candidates, where checkmarks denote retained models and the cross denotes a refit failure.}
  \label{fig:evolution}
\end{figure}

Figure~\ref{fig:evolution} tracks five-seed local progression across T1, T2 Embryo, T2 Heart, and T3 over the autonomous run, which completed in 6.6 hours across 407 steps. The local composite rose by 5.4\% from 181.81 to 191.62, with gains on every task and the largest increases on the two cardiac tasks, including an 8.8\% gain on whole-heart extrapolation. Once the spatial and knockout models passed both checks, Cell-RSI held them fixed and continued refining T1.

\paragraph{What Drove the Verified Gains.}
On T1, the agent calibrated cardiac maturation directions from the filtered reference atlases, added coupled flow matching restricted to expressed genes, and tapered high-index SVD components with residual gene-mean correction, raising the five-seed mean by 7.4\% (+4.48). On T2 Embryo, adjusting six clusters independently lowered accuracy, and synchronizing global gene means reversed the drop. Using four germ-layer groups on the fixed scaffold gained 0.7\% (+0.50). On T3, harmonizing cell-type labels across stages and imputing sparse MERFISH counts from same-lineage neighbors outperformed stage mixing alone, adding 3.2\% (+1.94).

\paragraph{Why Biological Verification Matters.}
The 3D heart trajectory in Figure~\ref{fig:evolution}b shows how biological checks change model selection. Global maturity weighting gave the largest local heart-crop gain (13.9\%) by tracking late-stage expression shifts. After refitting to E12.5, this unconstrained rule over-sampled non-myocyte donors, dropping the cardiomyocyte proportion to 23.4\% and pushing total variance below the 575 threshold. The \rolever{} and \rolemon{} rejected the candidate and logged the failure, prompting the \roleexec{} to adopt lineage-stratified donor quotas. That rule kept cardiomyocytes at 43.3\% and variance at 581.2 with an 11.5\% local gain (+6.29).

\subsection{Phase~3 Test-Set Evaluation}

\begin{table}[t]
  \centering
  \caption{Phase~3 Agent Track test-set results of Team MR-CAS under Eq.~\eqref{eq:composite}, where $S_{\mathrm{T1}} = 0.25\,\mathrm{DES} + 0.25\,\mathrm{DCS} + 0.30\,\mathrm{MMD} + 0.20\,\mathrm{CSS}$, $S_{\mathrm{T2}} = 0.25[0.5(\mathrm{DES}+\mathrm{DCS}) + 0.6\,\mathrm{MMD}+0.4\,\mathrm{CSS} + (1/3)(\mathrm{SDD}+\mathrm{ODS}+\mathrm{TSR}) + \mathrm{NFS}]$, and $S_{\mathrm{T3}} = 0.30\,\mathrm{DES} + 0.25\,\mathrm{DCS} + 0.25\,\mathrm{PSS} + 0.20(0.6\,\mathrm{MMD}+0.4\,\mathrm{CSS})$.}
  \label{tab:online_results}
  \small
  \setlength{\tabcolsep}{1.0pt}
  \renewcommand{\arraystretch}{1.15}
  \begin{tabular*}{0.88\linewidth}{@{\extracolsep{\fill}}lrrrrrrrrrr@{}}
    \toprule
    & \multicolumn{2}{c}{Gene expr.} & \multicolumn{2}{c}{Cell state} & \multicolumn{3}{c}{Spatial org.} & Nbr. & KO & \\
    \cmidrule(lr){2-3}\cmidrule(lr){4-5}\cmidrule(lr){6-8}\cmidrule(lr){9-9}\cmidrule(lr){10-10}
    Cell-RSI & DES & DCS & MMD & CSS & SDD & ODS & TSR & NFS & PSS & Score \\
    \midrule
    T1 Cardiac & 75.75 & 85.51 & 85.20 & 82.55 & -- & -- & -- & -- & -- & \textbf{82.38} \\
    T2 Embryo & 66.90 & 73.24 & 79.82 & 69.47 & 98.01 & 100.00 & 100.00 & 81.47 & -- & \textbf{81.64} \\
    T2 Heart & 68.66 & 74.48 & 75.34 & 81.62 & 90.05 & 50.95 & 100.00 & 78.69 & -- & \textbf{77.11} \\
    T3 \textit{Ctnnb1} & 67.52 & 75.05 & 64.74 & 70.24 & -- & -- & -- & -- & 96.67 & \textbf{76.57} \\
    \midrule
    \multicolumn{10}{@{}l}{Weighted composite} & \textbf{238.34} \\
    \bottomrule
  \end{tabular*}
\end{table}

Table~\ref{tab:online_results} reports the Phase~3 Agent Track test-set leaderboard results of Team MR-CAS, which ranked first overall with a weighted composite score of 238.34 under Eq.~\eqref{eq:composite} \cite{ve2026challenge}. Both spatial tasks reached 100.00 on tissue scale but diverged on occupancy, scoring 100.00 on embryo and 50.95 on heart. On T3, perturbation severity reached 96.67, and cell-state distribution scored 64.74. Tissue scale and mean perturbation amplitude can miss errors in local cell placement and cellular heterogeneity, so multi-metric monitoring is necessary.

\subsection{Agent-Discovered Biological and Spatial Insights}

\begin{figure}[t]
  \centering
  \includegraphics[width=0.91\textwidth]{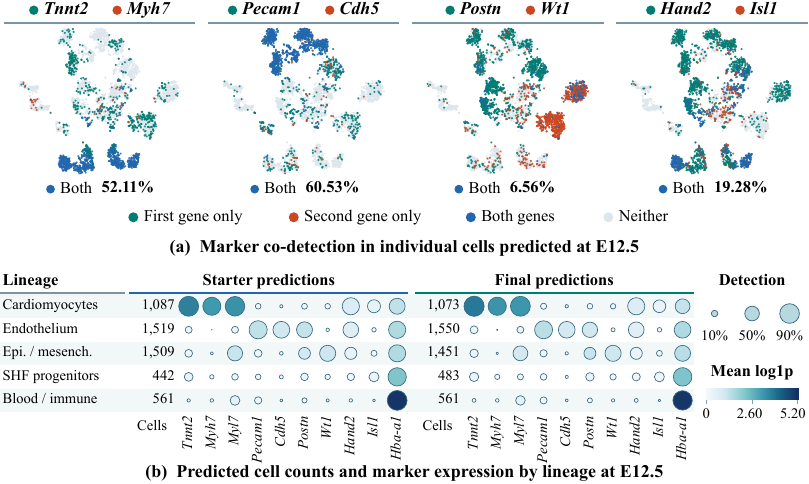}
  \caption{T1 Final E12.5 cardiac prediction (5,118 cells). \textbf{(a)}~t-SNE with marker co-detection among expressing cells. \textbf{(b)}~Lineage counts and markers, where dot area denotes detection rate, color denotes mean $\log(1+\mathrm{CP10K})$, and SHF is second heart field.}
  \label{fig:cardiac}
\end{figure}

\paragraph{T1. Sharpening lineage boundaries in cardiac transcriptomes.}
In the predicted E12.5 heart, Cell-RSI kept distinct cellular states separate (Figure~\ref{fig:cardiac}a). Canonical endothelial markers \textit{Pecam1} and \textit{Cdh5} co-occurred in 60.53\% of expressing cells, but epicardial \textit{Wt1} and mesenchymal \textit{Postn} co-occurred in only 6.56\% despite both being abundant in the epicardial--mesenchymal compartment. Under identical lineage weights (Figure~\ref{fig:cardiac}b), whole-heart mean \textit{Postn} expression stayed nearly constant (0.71 to 0.69). Within \textit{Pecam1}$^{+}$\textit{Cdh5}$^{+}$ endothelial cells, Cell-RSI lowered ectopic \textit{Postn} from 0.83 to 0.44 and raised it in non-endothelial cells from 0.69 to 0.75, tightening lineage boundaries with little change in lineage proportions.

\begin{figure}[t]
  \centering
  \includegraphics[width=0.91\textwidth]{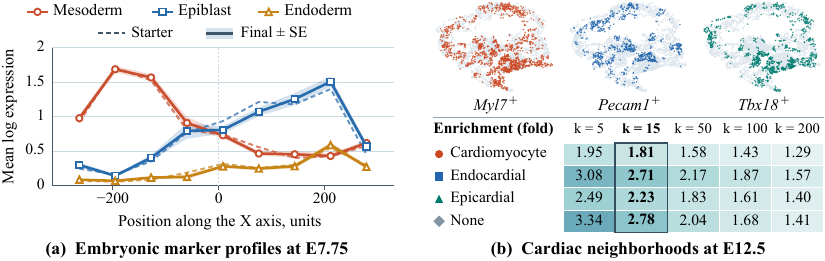}
  \caption{T2 Final spatial predictions. \textbf{(a)}~Nine X-bin means of 5,000 E7.75 cells (167--737/bin, $\pm$1 SE). \textbf{(b)}~100-unit XY slice (3,435 cells) and 3D $k$-NN enrichment (25,179 cells, $k=15$ boxed).}
  \label{fig:spatial}
\end{figure}

\begin{figure}[t]
  \centering
  \includegraphics[width=0.90\textwidth]{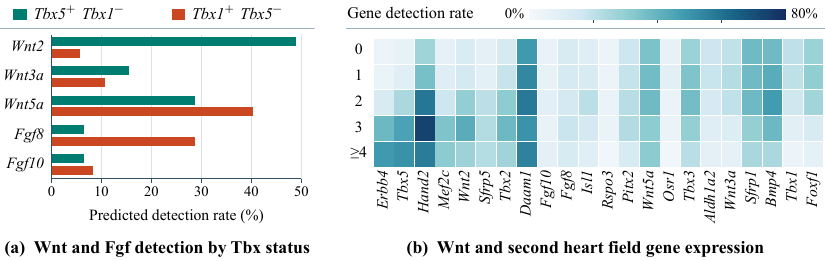}
  \caption{T3 Final E8.75 \textit{Ctnnb1} knockout prediction (7,449 cells). \textbf{(a)}~Wnt/Fgf detection in 733 \textit{Tbx5}$^{+}$\textit{Tbx1}$^{-}$ and 1,318 \textit{Tbx1}$^{+}$\textit{Tbx5}$^{-}$ cells. \textbf{(b)}~22 Wnt/SHF genes by cardiac marker count.}
  \label{fig:knockout}
\end{figure}

\paragraph{T2. Embryonic axis polarity and 3D cardiac microdomains.}
On T2 Embryo, synchronizing global gene means across four germ-layer groups recovered the opposing spatial polarity of mesoderm and epiblast programs across the E7.75 embryo (Figure~\ref{fig:spatial}a). On T2 Heart, block-local assignment organized predicted E12.5 cells into coherent anatomical neighborhoods. At $k=15$, same-lineage enrichment reached $1.81\times$ for cardiomyocytes, $2.71\times$ for endocardial cells, and $2.23\times$ for epicardial cells relative to whole-heart frequencies. This enrichment persisted from $k=5$ to $k=200$ (Figure~\ref{fig:spatial}b), consistent with layered myocardial, endocardial, and epicardial organization.

\paragraph{T3. Lineage-selective disruption under mesodermal \textit{Ctnnb1} deletion.}
In the predicted E8.75 mesodermal \textit{Ctnnb1} knockout, Cell-RSI separated two cardiac progenitor states marked by \textit{Tbx5} and \textit{Tbx1} (Figure~\ref{fig:knockout}a). Among mutually exclusive cells, \textit{Wnt2} appeared in 48.84\% of \textit{Tbx5}$^{+}$\textit{Tbx1}$^{-}$ cells and 5.61\% of \textit{Tbx1}$^{+}$\textit{Tbx5}$^{-}$ cells. \textit{Fgf8} showed the reverse pattern at 6.41\% and 28.68\%. Stratifying all 7,449 cells by six contractile markers (\textit{Myl7}, \textit{Ttn}, \textit{Csrp3}, \textit{Nppa}, \textit{Nppb}, and \textit{Bmp10}) showed that among cells with at least four markers ($n=282$), 51.06\% expressed \textit{Tbx5} and 3.55\% expressed \textit{Tbx1}, compared with 6.05\% and 20.32\% among marker-negative cells (Figure~\ref{fig:knockout}b). This matches the known effect of mesodermal \textit{Ctnnb1} deletion \cite{klaus2007distinct,lin2007beta,kwon2007canonical,klaus2012wnt}. Loss of canonical Wnt/$\beta$-catenin signaling selectively impairs \textit{Tbx1}$^{+}$/\textit{Fgf8}$^{+}$ second heart field deployment into cardiomyocytes while leaving \textit{Tbx5}$^{+}$/\textit{Wnt2}$^{+}$ first heart field differentiation relatively intact.

\section{Conclusion and Future Work}

We developed \textbf{Cell-RSI} to automate iterative refinement of developmental models across cardiac transcriptomes, 3D morphogenesis, and genetic perturbations. Across all four tasks, Cell-RSI consistently outperformed starting baselines by pairing matched-seed validation with post-refit biological checks. Feeding failure diagnostics back into subsequent edits filtered out invalid updates and recovered coherent lineage boundaries, 3D architecture, and perturbation-selective programs.

Future work will extend Cell-RSI by integrating chromatin and lineage-tracing priors into hypothesis generation and verification, alongside cross-task memory in the \rolemon{}. These structural improvements will generalize the framework to broader developmental settings, helping agents propose testable hypotheses and uncover developmental rules in organogenesis, lineage specification, and combinatorial perturbations.

\clearpage
\begin{ack}
We acknowledge the Virtual Embryo Challenge \cite{cao2026towards,ve2026challenge} and its organizers for maintaining the evaluation server, and we credit Dr.\ Qingquan Zhang, Dr.\ Neil Chi, and Dr.\ Neil Chi's group at the University of California, San Diego (UCSD) for generating the datasets \cite{zhang2026heart}. The competition datasets are used in this work with prior approval from Dr.\ Neil Chi and the data-generating team.
\end{ack}

\bibliographystyle{unsrtnat}
\bibliography{main}

\end{document}